\documentclass[preprint,12pt, a4paper]{elsarticle}

\usepackage{amssymb}
\usepackage{hyperref}
\usepackage{minted} 

\journal{SoftwareX}

\begin{document}
\renewcommand{\labelenumii}{\arabic{enumi}.\arabic{enumii}}

\begin{frontmatter}



\title{MPMMine Leaderboard: a platform for systematic evaluation of Mathematical Programming model mining algorithms}


\author[label1]{Tomasz P.~Pawlak}
\author[label2]{Rafał Stachowiak\corref{cor2}}
\address{Institute of Computing Science, Poznan University of Technology, Poland}
\address[label1]{tpawlak@cs.put.poznan.pl}
\address[label2]{rstachowiak@cs.put.poznan.pl}
\cortext[cor2]{Corresponding author}

\begin{abstract}


Constraint Acquisition and Mathematical Programming (MP) model mining from domain knowledge artifacts have been reported in ways that are hard to compare and reproduce. This is due to the absence of broadly accepted experimental protocols, the use of bespoke benchmarks, ad-hoc quality measures, incompatible data formats, and differing MP model representations.
This paper presents the MPMMine Leaderboard, a benchmarking and reporting platform that supports fair, reproducible, and statistically grounded comparisons of MP model-discovery approaches based on a common experimental basis.
It runs each algorithm inside an isolated container, using a lightweight adapter to map standardized training data into implementation-specific input formats and to translate the mined MP models back into MiniZinc. Benchmarks come from the MPMMine dataset and can be executed either locally or on distributed clusters via Slurm. Evaluation uses k-fold cross validation over multiple ground-truth formulations, parameter instances, and training-set sizes, yielding informative measures along with aggregated means and confidence intervals.
The platform enables researchers to study how much MP model structure can be recovered from different types of domain knowledge, such as solutions, non-solutions, natural-language descriptions, and combinations of these artifacts. It also provides an evaluation infrastructure for testing new methods against established results, supporting regression testing, ablation studies, and reproducibility. It allows controlled comparisons of otherwise incompatible implementations of entirely different approaches, including symbolic methods, evolutionary search, formal techniques, and generative AI.

\end{abstract}


\end{frontmatter}


\section*{Required Metadata}
\label{}

\section*{Current code version}
\label{}


\begin{table}[!h]
\begin{tabular}{|l|p{6.5cm}|p{6.5cm}|}
\hline
\textbf{Nr.} & \textbf{Code metadata description} & \textbf{Please fill in this column} \\
\hline
C1 & Current code version & v0.1.0.20261002 \\
\hline
C2 & Permanent GitHub link to code/repository used for this code version & \url{https://github.com/MPMMine/Leaderboard} \\
\hline
C3 & Legal Code License   & Apache 2.0 \\
\hline
C4 & Code versioning system used & Git \\
\hline
C5 & Software code languages, tools, and services used & Python \\
\hline
C6 & Compilation requirements, operating environments \& dependencies &
To build: Python 3.14+, uv;
Runtime dependencies: Docker 29+, MiniZinc 2.10+, Gurobi 13+
\\
\hline
C7 & If available Link to developer documentation/manual & \url{https://github.com/MPMMine/Leaderboard/blob/main/README.md} \\
\hline
C8 & Support email for questions & \href{mailto:mpmmine@cs.put.poznan.pl}{mpmmine@cs.put.poznan.pl} \\
\hline
\end{tabular}
\caption{Code metadata (mandatory)}
\label{} 
\end{table}

\textbf{Main text}\\




\section{Motivation and significance}\label{sec:motivation}



\subsection{Background} 
Mining Mathematical Programming (MP) models \cite{williams2013model,essentialsOfConstraintProgramming} from domain-knowledge artifacts has been studied for over 25 years \cite{STACHOWIAK2026100905,Cappart2025}. Most work targets learning constraints \cite{bessiere2017constraint,PAWLAK2021100896,LOMBARDI2017343,Tsouros_Berden_Guns_2024,PAWLAK20171141,BESSIERE2023103896,doi:10.1142/S0218213024500209} and objective functions \cite{akgun2022conjure,TESO2017166} from variable and parameter values \cite{bessiere2017constraint,PAWLAK2021100896,LOMBARDI2017343,PAWLAK20171141} (e.g., feasible traveling salesman tours) or by querying a~user \cite{BESSIERE2023103896,doi:10.1142/S0218213024500209} (e.g., is the tour valid?). The field also covers conformance checking \cite{Lazaar2012} and enhancement~\cite{Tsouros_Berden_Prestwich_Guns_2025,Tsouros2020} of MP~models. 

Research on \emph{MP model mining} is still fragmented and lacks widely adopted standards, including benchmark suites, quality measure, data formats, evaluation protocols, and even MP model representations. Although high-level modeling languages such as MiniZinc \cite{minizinc1}, AMPL \cite{fourer2003ampl}, and ESSENCE \cite{essence} are increasingly used for manual modeling, most mining algorithms do not exploit their abstractions; instead, they operate on low-level expressions that are often size-limited to reduce computational cost. Recent structuring efforts have made initial progress: \emph{MPMMine} \cite{mpmmine} is a~fully standardized dataset for benchmarking MP model mining. It includes tens of problems across diverse domains, reference MiniZinc models reflecting different problem variants, tens of aligned natural-language descriptions, various parameter instances per model, and thousands of solution and non-solution examples per instance---about six million files in total with a~consistent structure, naming, and formats. The dataset comes with the \texttt{mpmmine-py} library to facilitate its use in Python, as about half of the open-source MP mining implementations are in Python. 

Previous work rarely compares algorithm performance experimentally against the state-of-the-art. Even when comparisons occur, missing details hinder reproducibility and extension due to factors like custom evaluation protocols, undocumented procedures for obtaining training and test sets, and narrow problem classes tailored to the strengths of specific algorithmic designs. The absence of systematic comparisons makes it difficult to reach a consensus on which algorithms perform best in the field.

\subsection{Contributions}
In this work, we cover the problem of the systematic evaluation and comparison of the performance of MP model discovery algorithms. Our contribution is twofold. First, we introduce \emph{MPMMine Leaderboard}, a platform that:
\begin{enumerate}
    \item Runs MP model mining algorithms against the MPMMine dataset,
    \item Performs statistical analyzes on the outcomes,
    \item Visualizes the resulting metrics through an interactive dashboard,
    \item Provides precomputed statistics for multiple state-of-the-art algorithms to provide a baseline for comparison.
\end{enumerate}

While implemented in Python, the MPMMine Leaderboard can run algorithms from almost any language or stack in isolated containers. Adapters mediate communication: each adapter implements a~standard interface to (a) configure the container for a~specific implementation, (b) convert training data from the standard format to the implementation's format, and (c) translate the discovered MP model back into MiniZinc. The MPMMine Leaderboard manages evaluation, statistical analysis, and report generation.

It is integrated with the Slurm workload manager \cite{jette2023architecture} for running large-scale evaluations in distributed HPC environments.

The second contribution is a~\emph{systematic comparative experimental evaluation of four algorithms}: ARNOLD \cite{ijcai2019p158}, AutoSynthMILP \cite{PAWLAK20171141}, ESOCCS \cite{pawlak2019synthesis,10.1145/3205455.3205504}, and GOCCS \cite{pawlak2018synthesis}, against 20 problems, 28 ground-truth models, and 381 problem instances, comprising about 8GB of data compiled into an interactive dashboard.\footnote{\label{fn:cloud}\url{https://mpmmine.streamlit.app}} As the development of the MPMMine Leaderboard continues, we will iteratively expand the database of precomputed results with new algorithms and artifacts added to MPMMine.

\subsection{Use cases}
A common use scenario involves developing a new MP mining algorithm, with the researcher seeking a~systematic comparison against a~baseline. To connect it to the MPMMine Leaderboard, the researcher must (a) supply an~adapter that precisely specifies the runtime environment and adapts input/output to the algorithm's specifics, (b) execute the benchmark script, and (c) run the statistics script to generate the report. If desired, the results and statistics may be contributed to the baseline through a GitHub pull request.

In this manner, the MPMMine Leaderboard \emph{standardizes the evaluation stage} in the development of MP mining algorithms, enhances the \emph{reproducibility and comparability of results}, and supports the systematic \emph{identification of the best-performing algorithms}.

\section{Software description}\label{sec:software}



\begin{figure*}[tbh]
    \centering%
    \includegraphics[width=1.0\linewidth,trim={0 0 0 0},clip]{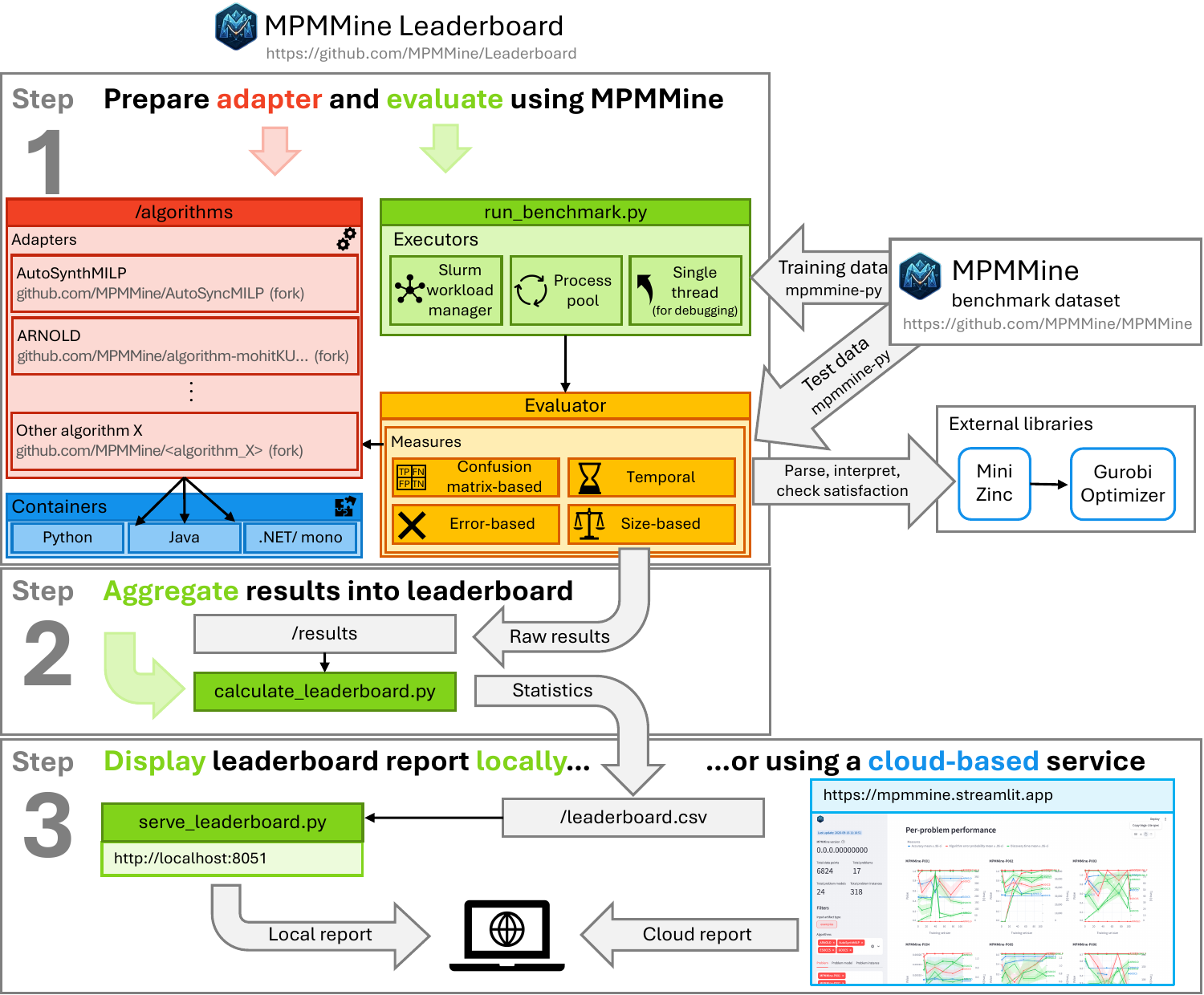}%
    \caption{Architecture of MPMMine Leaderboard.}%
    \label{fig:software:arch}%
\end{figure*}

\subsection{Architecture}
Figure \ref{fig:software:arch} presents the architecture and a representative workflow of the MPMMine Leaderboard platform. The system is organized into multiple components, each exposed via a dedicated entry-point Python script. The benchmarking module (Step 1 in the figure) is launched via the \texttt{run\_benchmark.py} script. It integrates with the Slurm workload manager \cite{jette2023architecture} to enable distributed evaluation, while also allowing local runs via a process pool. In addition, it provides a single-thread mode to simplify debugging.

Running a benchmark requires an algorithm adapter placed in a subdirectory under \texttt{/algorithms}. Each adapter must include three elements: a~\texttt{manifest.json} file that provides basic information about the algorithm, an \texttt{adapter.py} file that derives from \texttt{AbstractAdapter} and implements its abstract methods, and a~\texttt{Dockerfile} \cite{merkel2014docker} describing the execution environment. The \texttt{adapter.py} script is responsible for preparing the container, translating the given training data into the algorithm's expected format, executing the algorithm inside the container, and converting the resulting model into MiniZinc format. The \texttt{Dockerfile} should point to the algorithm's source code, which is maintained in a~separate Git repository forked under the MPMMine organization. Additional files can be included if needed, such as a~container entry script and/or a~license file. MPMMine Leaderboard already ships with adapters for several algorithms.

The platform accesses the MPMMine dataset's training and test splits through the \texttt{mpmmine-py} library. For parsing, interpretation, and satisfaction checking, it relies on MiniZinc via the \texttt{minizinc} Python package, along with the Gurobi solver \cite{gurobi}. Gurobi is chosen for its strong performance across continuous, discrete, and mixed problem types relative to the open-source solvers available through MiniZinc, and because it provides free academic licenses for research use.

The raw benchmarking outputs are stored in the \texttt{/results} folder. In Step 2, the \texttt{calculate\_leaderboard.py} script consolidates these files and computes summary statistics, which are written to \texttt{/leaderboard.csv}. This CSV serves as the primary data source used to render the report.

The \texttt{serve\_leaderboard.py} script (Step 3) launches a~Streamlit-based\footnote{\url{https://streamlit.io/}} web server that hosts an interactive report of data from \texttt{/leaderboard.csv}. It allows users to filter and explore results by algorithm, problem, and quality measure, and to examine statistics from problem-, model-, and algorithm-focused perspectives in both graphical and tabular formats. Alternatively, one may upload \texttt{leaderboard.csv} to the cloud-based service.\footref{fn:cloud}

\subsection{Benchmarking}
MPMMine Leaderboard enables benchmarking of supervised passive-learning MP model discovery methods against all benchmarks contained in the MPMMine dataset \cite{mpmmine}, where the input consists of example solutions and non-solutions. It accommodates two-class scenarios in which both solutions and non-solutions are available, as well as a~one-class scenario where only solutions are used for training. The leaderboard evaluates algorithm performance across different ground-truth formulations of MP models for the same task, multiple parameterization instances, and scaling with training-set sizes ranging from 5 to 100 examples per run. A~k-fold cross-validation procedure is used to measure accuracy, algorithmic error probability, discovery time, size-related measures, and the variance of these metrics. While training uses only the data specified in \texttt{manifest.json} (e.g., one-class), testing includes both solutions and non-solutions to compute quality measures that depend on both. Using these data, it systematically computes the 95\% confidence intervals for the means of each individual measure, showing the range within which the algorithms' performance lies.

\subsection{Reproducibility}
The tool provides multiple mechanisms to ensure that results can be reproduced. The complete setup, including the random seed, is stored in the corresponding \texttt{config.json} file within an experiment-specific folder in \texttt{/results}, where the nested directory levels map to descriptive names for algorithms, problems, models, instances, and training set sizes, respectively. It also captures the full standard output and standard error produced by the algorithms, the MP models found for each fold, the warning and error messages from MiniZinc, and the identifiers of the specific examples used during testing. In addition, it logs the version of the MPMMine dataset, although the dataset enforces strict backward-compatibility policies to ensure long-term reproducibility. It also records execution-environment details such as CPU model, hostname, and versions of software libraries. The source code of the evaluated algorithm is linked to a~specific version via a~repository fork in the MPMMine organization on GitHub.

\subsection{Reporting}
An interactive report presents multiple analyzes, including a~global ranking of algorithms w.r.t.~the chosen measure, offering highly aggregated performance summaries. This helps identify the algorithm that performs best overall. For more detailed inspection, it includes per problem/model/instance plots designed to compare algorithms against specific settings. In addition, per-algorithm plots allow for checking a~single algorithm across many problems. Each plot is accompanied by the corresponding data tables. The report also displays raw statistics for the subset of the \texttt{leaderboard.csv} file that remains after filtering and lets users search and reorder individual entries. To support the analysis of newly produced results, the interface can generate a~report from an uploaded CSV.

\section{Illustrative examples}\label{sec:examples}


Below, we discuss each step from Figure~\ref{fig:software:arch} separately.

\subsection{Adapter preparation and benchmark run}
To add an algorithm to the Leaderboard, create its adapter and place it in an algorithm-specific subdirectory within \texttt{/algorithms}. The \texttt{manifest.json} file should specify the algorithm-related requirements. Below is a~commented example for ARNOLD \cite{ijcai2019p158}:
\begin{minted}[fontsize=\footnotesize]{json}
{
  "name": "ARNOLD", /* shall be the same as directory name */
  "description": "AcquiRing NOn-Linear moDels",
  "objective": { /* discovered objective function types */
    "linear": false,
    "nonlinear": false
  },
  "constraints": { /* discovered constraint types */
    "linear": true,
    "nonlinear": true,
    "global": false
  },
  "variables": { /* supported types of variables */
    "binary": false,
    "continuous": false,
    "integer": true
  },
  "language": { /* representation of the output MP model */
    "name": "MiniZinc",
    "level": "high"
  },
  "artifacts": { /* training domain knowledge artifacts required */
    "examples": {
      "feasible": true,
      "infeasible": false,
      "unlabelled": false,
      "dependent_variable": false
    }
  },
  "references": [ /* list of BibTex-like entries; omitted for brevity */ ],
  "links": {
    "paper": "https://doi.org/10.24963/ijcai.2019/158",
    "repo": "https://github.com/mohitKULeuven/arnold",
    "repo_fork": "https://github.com/MPMMine/algorithm-mohitKULeuven-arnold"
  }
}
\end{minted}
Next, describe the algorithm's runtime environment using \texttt{Dockerfile}. Since ARNOLD is written in Python, we use the \texttt{python:3.7-slim} image, install the required additional packages, clone the repository, and then sleep indefinitely while waiting for actual commands:
\begin{minted}[fontsize=\footnotesize,breaklines]{Dockerfile}
FROM python:3.7-slim

# Install git and MiniZinc
RUN apt-get update && apt-get install -y --no-install-recommends \
    git \
    minizinc \
    && rm -rf /var/lib/apt/lists/*

# Set the working directory
WORKDIR /app

# Clone the repository
RUN git clone https://github.com/MPMMine/algorithm-mohitKULeuven-arnold.git .

# Install the required Python packages
RUN pip install --no-cache-dir scipy numpy pymzn

# Default command (can be overridden at runtime)
CMD ["sleep", "infinity"]
\end{minted}
Next, implement \texttt{adapter.py}. To keep things brief, we include only a~commented stub that outlines what each function is meant to do. See the repository for the full script.
\begin{minted}[fontsize=\footnotesize,breaklines]{python}
class Adapter(AbstractAdapter):
  @override
  def __init__(self, configuration: Configuration):
    """
    Executes once before calling run(). This method is intended to prepare environment, e.g., build a Docker image. It is recommended that specific implementations of this method call super().__init__(configuration) to build the docker image, and then run this image as container using algorithm-specific requirements.
    """

  @override
  def run(self, train_data: pd.DataFrame, symbols: dict[str, MznVar], fold_id: int) -> str:
    """
    Runs the algorithm given the training data and fold identifier. 
    :param train_data: The pandas frame of training data.
    :param symbols: The dictionary of MiniZinc symbols extracted solely from the training data; no information is read from the reference MiniZinc model.
    :param fold_id: The index of the fold in k-fold cross validation; 1-based.
    :return: The resulting MiniZinc model.
    """

  @override
  def __del__(self):
    """
    Executes after completing all runs. This method is intended to clean up resources, e.g., stop the Docker container.
    """
\end{minted}
To execute the benchmark, run \texttt{python3 src/mpmmine/run\_benchmark.py <path\_to\_mpmmine\_dataset>}. If you run the script with no arguments, it will display the full list of available options. This will collect raw outcomes into the \texttt{/results} directory.

\subsection{Calculation of statistics}

To compile raw data into statistical summaries, run\\ \texttt{python3 src/mpmmine/calculate\_statistics.py <path\_to\_mpmmine\_dataset>}. This will generate the \texttt{leaderboard.csv} file, including means and 95\% confidence intervals of all measures aggregated over folds.

\subsection{Interactive report}

\begin{figure*}
    \centering%
    \includegraphics[width=1.0\linewidth]{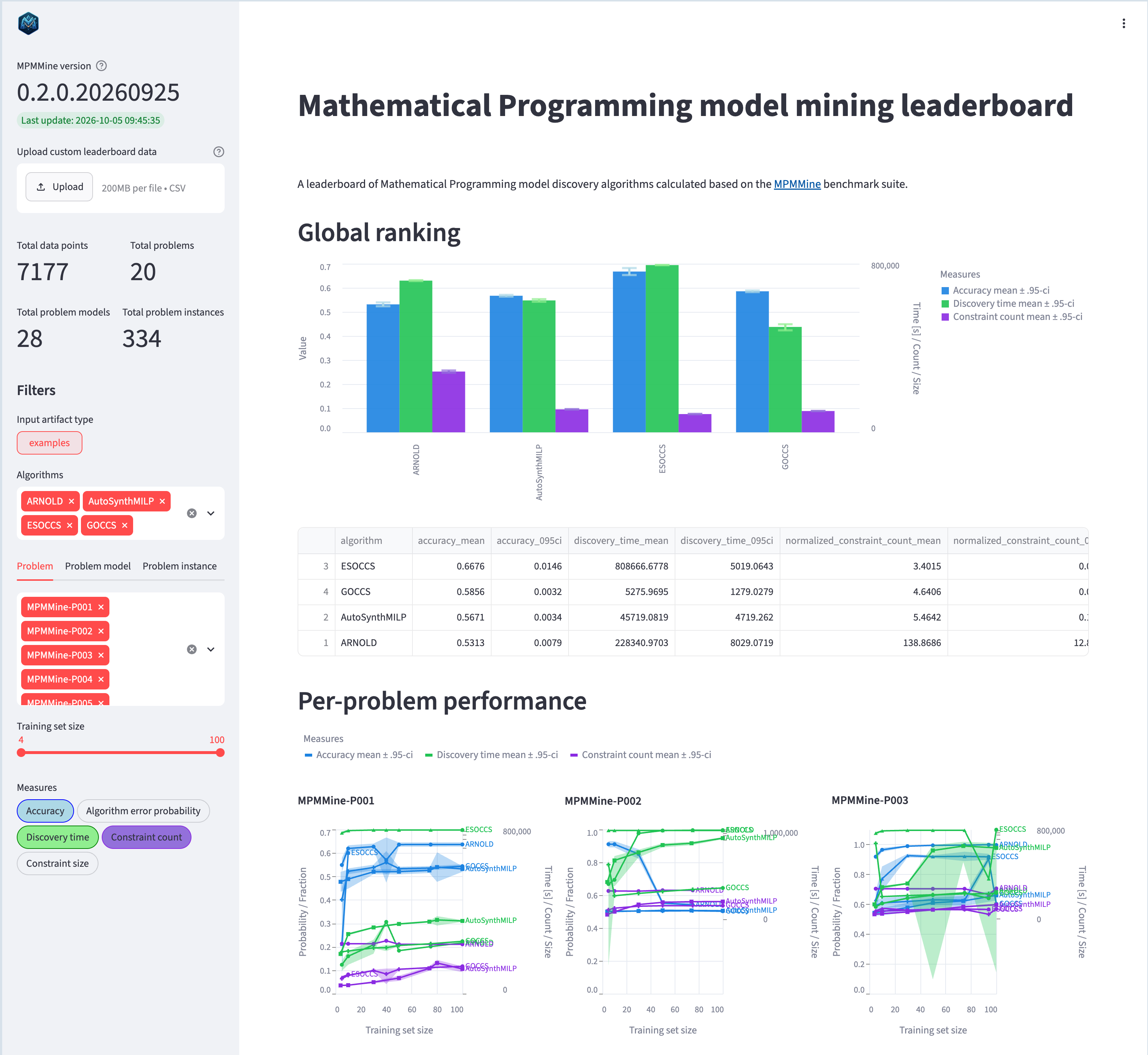}%
    \caption{The main view of the interactive report of MPMMine Leaderboard with visible sidebar, global ranking, and several per-problem rankings.}%
    \label{fig:examples:report}%
\end{figure*}

Run \texttt{python3 src/mpmmine/serve\_leaderboard.py} to display the report built on top of \texttt{leaderboard.csv} in a~default web browser. As an alternative, go to the cloud service\footref{fn:cloud} and upload the \texttt{leaderboard.csv} file. Figure~\ref{fig:examples:report} presents a~sample report featuring four algorithms: ARNOLD \cite{ijcai2019p158}, AutoSynthMILP \cite{PAWLAK20171141}, ESOCCS \cite{pawlak2019synthesis,10.1145/3205455.3205504}, and GOCCS \cite{pawlak2018synthesis}. In the left panel, the currently applied filters are displayed, including the chosen algorithms, problems, and measures. The main section contains the overall ranking along with per-problem performance plots. Scrolling further down reveals the algorithm-specific performance plots and a~table listing raw statistics.

\section{Impact}\label{sec:impact}




\subsection{New research opportunities}

MPMMine Leaderboard turns MP Model Mining into an experimentally comparable research field. It was designed specifically to address the lack of a~standardized benchmarking tool for discovering, validating, and enhancing MP models. The current Leaderboard contains 4 algorithms evaluated consistently on 20 problems, 28 models, and 381 instances. This enables research questions that are difficult to study systematically with isolated case studies, including cross-problem generalization, scalability, robustness to parameter changes, model equivalence, and the ability to recover alternative valid formulations.

A central motivation is the long-standing ``Holy Grail'' vision of Constraint Programming: enabling users to describe a~problem while computational methods automatically acquire an appropriate constraint model, solve it, and support its subsequent maintenance \cite{Freuder2018}. MPMMine provides an experimental foundation for studying this vision in the context of MP model discovery. It allows researchers to investigate how much MP model structure can be recovered from different forms of domain knowledge, including solutions, non-solutions, natural-language descriptions, and combinations of such artifacts.

\subsection{Improving existing research questions}

Existing MPMM algorithms have often been evaluated on small, individually constructed datasets, making comparisons difficult. The MPMMine benchmark fixes the experimental substrate and provides reproducible problems, models, instances, and domain-knowledge artifacts \cite{mpmmine}. Consequently, algorithms such as MILP-based synthesis \cite{PAWLAK20171141}, Grammatical Evolution for Constraint Synthesis (GECS) \cite{PAWLAK2021100896}, CP-based acquisition \cite{bessiere2017constraint}, and generative-AI approaches \cite{pmlr-v235-ahmaditeshnizi24a,huang2025orlm} can be evaluated under identical conditions. The Leaderboard supports systematic comparison not only of discovery accuracy but also of generalization, computational cost, and bloat. It can further support experiments on conformance checking and MP model enhancement, identified as distinct but related research threads \cite{STACHOWIAK2026100905}.

\subsection{Changes in daily research practice}

MPMMine reduces the need for researchers to construct bespoke benchmark collections, generate parameterized instances, prepare evaluation scripts, and manually reproduce competing experiments. Instead, researchers can use a~common open dataset and evaluation infrastructure to continuously test new implementations against existing results. This facilitates regression testing, ablation studies, reproducibility, and cumulative empirical progress. It also enables controlled experiments that compare symbolic methods, evolutionary search, CP techniques, and generative AI under the same experimental conditions.

\subsection{Use and dissemination}

The current impact is primarily scientific and methodological. The public Leaderboard provides an inspectable record of experiments, while MPMMine is accompanied by citable research describing its benchmark design and motivation \cite{mpmmine}. The infrastructure is designed to grow incrementally: new algorithms, problems, models, and evaluation measures can be added without changing the basic experimental protocol.

\subsection{Relationship to existing modeling tools and industrial potential}

MPMMine Leaderboard does not replace mature expert-oriented modeling tools. Systems such as Savile Row \cite{savilerow} and Conjure \cite{akgun2022conjure} already assist users through high-level declarative modeling, automatic reformulation, and translation to multiple solver backends. MPMMine Leaderboard addresses a~different problem: a~\emph{systematic evaluation of methods that discover models from domain knowledge and examples}, including methods that may eventually complement expert-oriented modeling systems.

The industrial relevance of such research is supported by the growing role of computational decision models and simulation in industry. Gartner \cite{gartner2026dip} defines Decision Intelligence Platforms as a~market in which decision modeling, analytics, and AI are combined to support, augment, and automate decision making; optimization and simulation are among the capabilities incorporated into these platforms. This places executable decision models directly within an emerging enterprise technology category rather than treating them solely as research artifacts. In engineering, a~2025 McKinsey--NAFEMS study \cite{mckinsey2025simulation} reports that traditional simulation tools are used by 99\% of surveyed engineering organizations, whereas AI/ML-based simulation has been used by two-thirds of respondents but is deployed at scale by only 5\%. These findings illustrate both the established industrial value of computational models and the continuing gap between mature modeling practice and emerging automated model-generation technologies. MPMMine Leaderboard therefore provides research infrastructure for evaluating technologies that could make the discovery, validation, and maintenance of MP models more systematic and reproducible while retaining expert control.

\section{Conclusions}\label{sec:conclusions}



The MPMMine Leaderboard is a missing piece of infrastructure for the MP model mining research. It combines a~curated suite of benchmarks with a~consistent evaluation protocol and a~public results table. By holding datasets, measures, and reporting rules constant, the MPMMine Leaderboard enables fair and reproducible comparisons of MP model-discovery methods in terms of accuracy, algorithmic error probability, computational cost, and model size under the same conditions.

In addition to benchmarking, the platform is intended to facilitate research. It allows controlled investigations of how different forms of domain-knowledge artifacts influence the recoverability of MP structure, and it promotes cumulative advances via reproducible experiments, regression testing, and transparent baselines. In this sense, MPMMine Leaderboard makes the broader goal of automated MP model discovery concrete by translating it into a~set of measurable and repeatable tasks.

Planned extensions of the MPMMine Leaderboard include:
\begin{itemize}
    \item Expanding the set of pre-evaluated algorithms, with particular emphasis on approaches from different paradigms, such as active learning \cite{BESSIERE2023103896,Tsouros2020} and text-to-model methods \cite{michailidis_et_al:LIPIcs.CP.2024.20}, which are becoming increasingly relevant.
    \item Re-assessing current algorithms as new benchmarks and artifacts are added to MPMMine, including alternative ground-truth formulations of MP models and new parameterizations;
    \item Introducing additional measures of MP model usefulness beyond the current basics, e.g., compression ratio for generalization, F-score, Matthew's Correlation Coefficient, feasible region volume, and related metrics; 
    \item Enhancing the submission pipeline to better support community contributions, continuous integration of new algorithms, and long-term archiving of executable experiment configurations.
\end{itemize}

\section*{Acknowledgements}
\label{}

This research was funded in whole or in part by the National Science Centre, Poland, grant number 2023/50/E/ST6/00237. For the purpose of Open Access, the author has applied a~CC-BY public copyright licence to any Author Accepted Manuscript (AAM) version arising from this submission.

\section*{CRediT authorship contribution statement}

\textbf{Tomasz P.~Pawlak}: Conceptualization, Funding acquisition, Investigation, Methodology, Resources, Software, Supervision, Validation, Writing -- original draft, Writing -- review and editing.
\textbf{Rafał Stachowiak}: Data curation, Visualization, Writing -- original draft.

\section*{Declaration of Generative AI and AI-assisted technologies in the writing process}
During the preparation of this work the authors used a large-language-model writing assistant to edit prose, correct grammar and spelling, and check formatting. The authors have reviewed and edited all AI-generated content as needed and take full responsibility for the content of the publication.

\section*{Declaration of competing interest}
The authors declare the following financial interests/personal relationships which may be considered as potential competing interests:

Tomasz P. Pawlak and Rafał Stachowiak report that financial support was provided by the National Research Centre, Poland.



\bibliographystyle{elsarticle-num} 
\bibliography{references}








\end{document}